%% file: main.tex
\documentclass[10pt,twocolumn,letterpaper]{article}
\usepackage[pagenumbers]{qcg_preprint}
\input{preamble_v88}

\title{QCG: Calibrated Directed Geometry for Planning\\with Visual World Models}
\author{%
\fontsize{10}{12}\selectfont Yuanpeng He\textsuperscript{1,4}, Pengqi Wang\textsuperscript{2}, Fangjing Li\textsuperscript{2}, Lijian Li\textsuperscript{3}, Qingsong Wen\textsuperscript{5}\\
\fontsize{10}{12}\selectfont Wenpin Jiao\textsuperscript{1}, Zhi Jin\textsuperscript{1}, Ceyao Zhang\textsuperscript{1,4}, Yaodong Yang\textsuperscript{1,4}, Yuanpei Chen\textsuperscript{4}\\[4pt]
\fontsize{9}{11}\selectfont \textsuperscript{1}Peking University\qquad\textsuperscript{2}Beijing Jiaotong University\qquad\textsuperscript{3}University of Macau\\
\fontsize{9}{11}\selectfont \textsuperscript{4}PKU-PsiBot Joint Lab\qquad\textsuperscript{5}Squirrel AI}
\hypersetup{pdfauthor={Yuanpeng He, Pengqi Wang, Fangjing Li, Lijian Li, Qingsong Wen, Wenpin Jiao, Zhi Jin, Ceyao Zhang, Yaodong Yang, Yuanpei Chen},pdftitle={QCG: Calibrated Directed Geometry for Planning with Visual World Models}}
\begin{document}
\maketitle\nobalance
\setcounter{topnumber}{1}
\flushbottom
\begin{abstract}
Visual world models support goal-image planning by predicting the consequences of candidate actions. A short predicted trajectory may cover only the initial stage of a necessary detour, so endpoint similarity can undervalue a useful route. Evaluating this progress calls for an estimate of the remaining cost to reach the goal. We introduce Quasimetric Cost-to-Go (QCG), which learns a directed estimate of remaining steps from recorded trajectories and predicted states to evaluate this progress. QCG uses step-count targets from training trajectories to learn nonnegative weights for visual distance and continuation cost in action scoring. These weights determine how much visual error to accept for a lower continuation cost and remain fixed across goal and candidate-budget changes. Across five pixel-control tasks and five independent training runs, QCG achieves $93.20\pm0.40\%$ mean success and surpasses recent state-of-the-art performance by 7.92 percentage points (9.29\% relative). When all controllers use the minimum visual cost along each predicted rollout, QCG retains a 49.44-point fair gain on long-goal TwoRoom.
\end{abstract}

\section{Introduction}
Visual world models enable goal-directed control by predicting the consequences of actions from image sequences~\cite{planet2019}. A planner evaluates candidate action sequences through their predicted states, executes a prefix, and replans from the next observation. Joint-embedding prediction~\cite{ijepa2023,vjepa2025} supports this search in latent space; PLDM~\cite{pldm2025}, LeWM~\cite{lewm2026}, and Sub-JEPA~\cite{subjepa2026} improve the predictive representations. To reach a goal across a dividing wall, an agent must first approach the doorway and then pass through it. A short prediction horizon may cover only the approach to the doorway. Endpoint similarity can then undervalue this necessary movement because it does not explicitly evaluate the remaining route to the goal.

\begin{figure}[t]
\centering\includegraphics[width=\columnwidth]{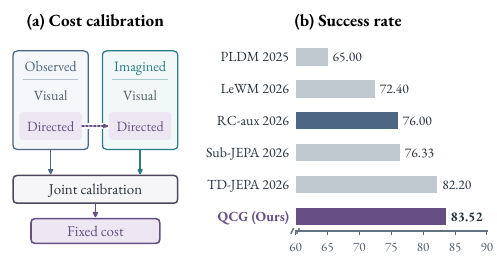}
\caption{\textbf{Calibrated progress for visual planning.} (a) Encoded and imagined sources provide paired visual and directed features for joint calibration; the dashed arrow transfers encoded-source scores to imagined sources. (b) Cube success (\%) under the study-specific settings in Sec.~\ref{sec:protocol}; shared-protocol comparisons appear in Table~\ref{tab:benchmark}. The marked x-axis begins at 60\%.}\label{fig:method}
\end{figure}

RC-aux learns budget-conditioned reachability~\cite{rcaux2026}, while TD-JEPA learns directed temporal costs from trajectories~\cite{tdjepa2026}. These methods provide scores for subsequent progress from predicted states, but the planner must also consider visual matching when selecting actions. Visual distance and continuation cost have different numerical scales, so adding them directly can let one term dominate the ranking simply because its values are larger. The challenge is to learn their relative weights from training data so that trajectory ranking accounts for both visual alignment and the cost of reaching the goal.

We introduce Quasimetric Cost-to-Go (QCG) to estimate the steps remaining from a predicted state to the goal, then learn its weight relative to visual distance in trajectory scoring (Fig.~\ref{fig:method}). QCG represents this estimate with an MRN-style directed distance head~\cite{mrn2023}, supervised by recorded transition lengths~\cite{qrl2023}. A recorded $k$-step path establishes a feasible route and may include detours, so $k$ bounds the shortest feasible path length from above. QCG penalizes estimates above $k$; this constraint leaves estimates at or below $k$ unpenalized. Because search evaluates predicted features, QCG also applies these bounds to imagined sources and aligns their goal scores with encoded sources. Finally, QCG fits nonnegative weights for visual distance and directed cost to remaining-step proxies from training trajectories.

At planning time, the terminal-cost controller combines endpoint visual error with the smallest directed cost along the rollout. The visual term preserves goal alignment, while the directed term credits a useful intermediate state even if the short rollout cannot yet reach the goal. Calibration sets their relative influence, and the fitted weights remain fixed across goal offsets and candidate budgets. This directly connects the learned progress estimate to the action-ranking decision posed above. QCG improves on RC-aux in all five tasks and reaches 100\% success on TwoRoom and Wall. On TwoRoom at goal offset 100, QCG retains a 49.44-percentage-point advantage when all controllers use the minimum visual cost along each rollout.

Our contributions are as follows:
\begin{itemize}[leftmargin=2.5em,labelwidth=0.5em,labelsep=0.6em,itemindent=0pt,listparindent=0pt,itemsep=1pt,topsep=3pt,parsep=0pt]
\item We train directed costs with transition upper bounds on encoded and predicted states, aligning goal scores to supervise imagined rollouts.
\item We jointly calibrate visual distance and directed cost by nonnegative least squares on training step proxies, gaining 10.06 points over raw fusion with unchanged predictive and directed models.
\item QCG combines visual matching with minimum directed cost in receding-horizon search and outperforms RC-aux, reaching $93.20\pm0.40\%$ mean success versus $85.28\pm0.55\%$, an absolute gain of 7.92 points and a 9.29\% relative gain.
\end{itemize}

\section{Visual planning and the cost interface}
\subsection{Predicting futures, selecting actions}
An offline dataset contains image--action trajectories $\tau=(o_{0:T},a_{0:T-1})$. An encoder maps each image to $z_t=e_\theta(o_t)$, and an action-conditioned predictor constructs a latent rollout $\hat z_{1:H}=F_\theta(z_t,A)$ for actions $A=a_{0:H-1}$. A goal image provides $z_g=e_\theta(o_g)$, connecting latent planning to visual goal-conditioned control~\cite{rig2018}. Model-predictive control optimizes a candidate sequence, executes its prefix, and replans from the next observation. The encoder, head, and cost receive visual features and candidate actions; environment state supplies episode initialization and success checking. The backbone follows the predictive objective of LeWM~\cite{lewm2026}. Its visual proximity feature is
\begin{equation}
\ell_2(z,g)=\|z-g\|_2^2.
\label{eq:visual}
\end{equation}
Visual distance anchors goal alignment; QCG complements it with a directed continuation cost.

\subsection{Directed progress over a short rollout}
\begin{figure*}[t]\centering
\includegraphics[width=\textwidth]{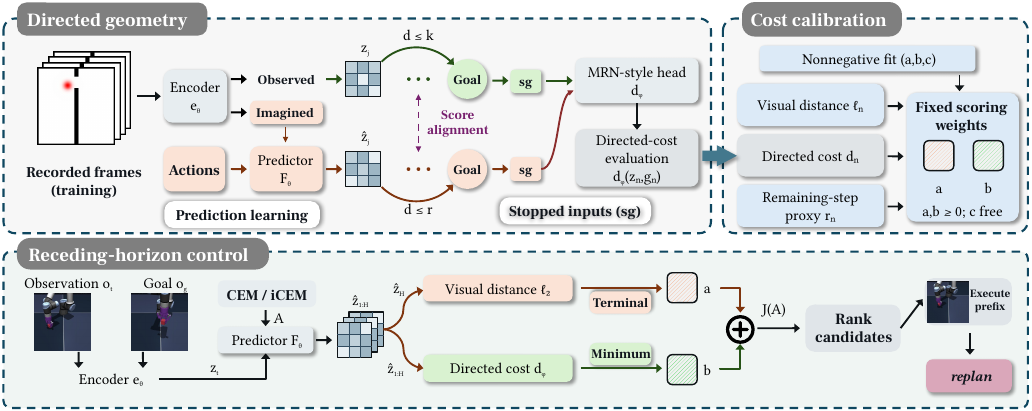}
\caption{\textbf{The QCG planning interface.} Directed cost is learned on stopped encoded and predicted features. Training trajectories fit nonnegative scoring weights and a free intercept $c$ before receding-horizon planning. Images show a recorded Cube observation, goal and next observation; imagined rollouts are latent features.}\label{fig:overview}\end{figure*}

TD-MPC connects short horizons to future returns through a learned terminal value~\cite{tdmpc2022}; QCG uses the directed-continuation score in Fig.~\ref{fig:overview}:
\begin{equation}
J(A;g)=a\ell_2(\hat z_H,z_g)
       +b\min_{1\le j\le H}d_\phi(\hat z_j,z_g).
\label{eq:deploy}
\end{equation}
The coefficients $a,b\ge0$ are fitted on training clips and fixed before evaluation. For a candidate whose terminal visual cost increases by $\delta_\ell>0$ but minimum directed cost decreases by $\delta_d>0$, the detour is preferred precisely when $b\delta_d>a\delta_\ell$. Calibration therefore learns the tradeoff between immediate visual alignment and the progress needed to reach the goal along a feasible continuation.

Temporal reduction summarizes costs across predicted time steps into a rollout score. Taking the minimum visual distance rewards proximity anywhere along the rollout, independently of the directed continuation signal. We compare Eq.~\ref{eq:deploy} with a rule that uses this minimum visual distance:
\begin{equation}
J_{\rm min}(A;g)=a\min_j\ell_2(\hat z_j,z_g)
             +b\min_jd_\phi(\hat z_j,z_g).
\label{eq:min}
\end{equation}
LC-min is the continuation baseline with minimum visual proximity; RC-min applies its fixed reachability factor to the same base reduction. QCG-L2 removes the directed term from the QCG checkpoint. These controls test directed progress using the same rule for visual distance. \parentrefsbody

\section{Calibrated directed geometry}
QCG first learns a directed source--goal score offline, then fits its weight relative to visual matching. Online search ranks predicted action sequences with the fixed calibrated cost and executes the selected prefix (Fig.~\ref{fig:overview}).

\subsection{A directed head for visual continuations}
An MRN-style head~\cite{mrn2023} maps source features $z$ and goal features $g$ to a directed scalar cost:
\begin{equation}
d_\phi(z,g)=\|u_\phi(z)-u_\phi(g)\|_2
 +\max_j[v_{\phi,j}(z)-v_{\phi,j}(g)]_+.
\label{eq:head}
\end{equation}
The maps $u_\phi$ and $v_\phi$ produce symmetric and asymmetric embeddings, evaluating source and goal with shared parameters. The norm is symmetric; the positive residual changes under source--goal reversal and encodes asymmetric progress.

\paragraph{Transition-constrained supervision.}
A recorded $k$-step transition supplies a feasible path from $z_i$ to $z_{i+k}$. The stop-gradient operator $\sg$ preserves forward values while blocking gradients through its argument. Following QRL~\cite{qrl2023}, we penalize costs exceeding its length:
\begin{equation}
\mathcal C_{\rm obs}=\mathbb E_{i,k}
 [\operatorname{ReLU}(d_\phi(\sg z_i,\sg z_{i+k})-k)^2].
\label{eq:obs}
\end{equation}
A recorded offset bounds the shortest feasible path length from above; it is not an equality target. This penalty leaves estimates at or below that offset unpenalized. Cross-trajectory pairs supply the complementary separation pressure that organizes the directed representation.

\begin{figure*}[t]\centering
\includegraphics[width=\textwidth]{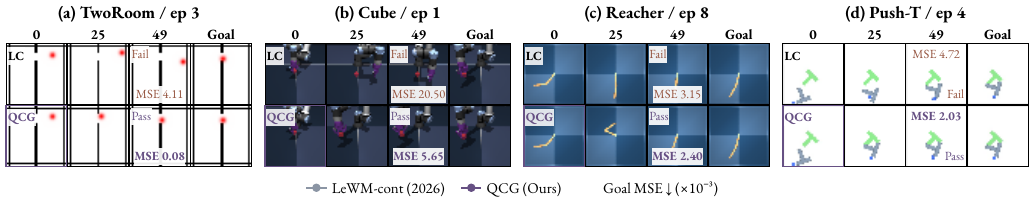}
\caption{\textbf{Executed behavior across four tasks.} Each pair shows frames 0, 25 and 49 and the shared goal. Frame-49 badges give goal-image MSE in units of $10^{-3}$, averaged over pixels and RGB channels after $[0,1]$ normalization. In-image labels show task completion. These are recorded QCG-only successes; aggregate success uses complete fixed episode sets.}\label{fig:execution}\end{figure*}

\paragraph{Supervision at imagined sources.}
For a prediction $\hat z_j$ of recorded feature $z_j$ and a later goal $z_g$ \mbox{at offset $r_j$, we impose}
\begingroup\postdisplaypenalty=10000
\begin{equation}
\mathcal C_{\rm pred}=\mathbb E_{j,g}
 [\operatorname{ReLU}(d_\phi(\sg\hat z_j,\sg z_g)-r_j)^2].
\end{equation}\endgroup
The bound supervises imagined inputs. We also align its score with the encoded source:
\begin{equation}
\mathcal L_{\rm align}=\mathbb E_{j,g}
 [d_\phi(\sg\hat z_j,\sg z_g)-\sg d_\phi(z_j,z_g)]^2.
\label{eq:align}
\end{equation}
The encoded-source score is a detached target; the imagined-source score is fitted to it through the shared head. Head losses do not update the predictive features through these inputs. Recorded executions are illustrated in Fig.~\ref{fig:execution}.

For the unsquared norm and positive maximum in Eq.~\ref{eq:head}, coordinatewise subadditivity gives $d(x,g)\le d(x,y)+d(y,g)$. Distinct observations can share features, so this specification defines a quasipseudometric without an injective representation. The structured-distance property follows the MRN and quasimetric foundations~\cite{mrn2023,quasimetric2022}; QCG uses it to organize directed progress.

\subsection{Common units through nonnegative calibration}
The controller combines visual precision with directed progress, but their raw units need not agree. We use nonnegative least-squares calibration~\cite{lawson1995} against a common remaining-step proxy from training clips of horizon $K$. Encoded and open-loop predicted sources yield tuples $(\ell_n,d_n,r_n)$. Within-trajectory rows use their recorded remaining offsets; cross-trajectory rows use a censoring target fixed at $K+2$ for all sampled pairs.
\begin{equation}
(a,b,c)=\argmin_{a,b\ge0,c}\sum_n(a\ell_n+b d_n+c-r_n)^2.
\label{eq:fit}
\end{equation}
All tasks and runs use the training-only calibration recipe in Supplementary Sec.~\ref{supp-sec:implementation}. Nonnegative slopes retain each feature's cost ordering. The intercept cancels in candidate ranking. Calibration precedes evaluation and remains fixed across subsequent goal offsets and solver conditions. The four-task controller follows Eq.~\ref{eq:deploy}; Wall follows the RC-aux task setup~\cite{rcaux2026}; we use a soft-minimum visual term, add the calibrated directed term, and disable reachability gating. The hard-minimum Wall control shares the visual reduction across methods to isolate directed scoring. Calibration fits source--goal tuples before rollout reduction: the fit sets feature units, while reduction defines temporal scoring.

\subsection{Scale and ranking properties}
Let $X=[\ell,d,\mathbf1]$ be the calibration design matrix and $w=(a,b,c)^\top$. For $D=\operatorname{diag}(\alpha,\beta,1)$ with $\alpha,\beta>0$, $w'=D^{-1}w$ preserves nonnegative slopes and satisfies $XDw'=Xw$. Corresponding calibration scores and temporal minima are unchanged by this feature-unit rescaling. Supplementary Sec.~\ref{supp-sec:implementation} discusses nonunique fits.

On a fixed candidate set, suppose an estimated score obeys $|\widehat J(A)-J^*(A)|\le\epsilon_J$ uniformly. If $\widehat A$ minimizes $\widehat J$ and $A^*$ minimizes $J^*$, then
\begin{equation}
J^*(\widehat A)-J^*(A^*)\le2\epsilon_J.
\end{equation}
The minimum reduction is nonexpansive. For $a,b\ge0$, its feature-error bound is:
\begin{equation}
\left|a\hat\ell_H+b\min_j\hat d_j-a\ell_H-b\min_jd_j\right|
\le a\epsilon_\ell+b\epsilon_d,
\end{equation}
where $|\hat\ell_H-\ell_H|\le\epsilon_\ell$ and $\max_j|\hat d_j-d_j|\le\epsilon_d$. In particular, the ordering of two candidates is preserved whenever their reference score gap exceeds $2(a\epsilon_\ell+b\epsilon_d)$. This condition relates candidate separation to featurewise score errors: calibration determines their contribution, while imagined-source alignment acts on the directed error.

\subsection{Training objective and optimization}
Define the softplus function $\operatorname{sp}_\beta(x)=\beta^{-1}\log(1+e^{\beta x})$ for $\beta>0$. Cross-trajectory spreading uses $\mathcal L_{\rm spread}=\mathbb E_{z,g}\operatorname{sp}_{0.1}(15-d_\phi(z,g))$. We minimize this head objective over $\phi$ and maximize it over $\lambda\ge0$:
\begin{equation}
\mathcal L_{\rm QCG}=\mathcal L_{\rm spread}+\mathcal L_{\rm align}+\lambda(\mathcal C_{\rm obs}+\mathcal C_{\rm pred}-\varepsilon).
\label{eq:objective}
\end{equation}
Spreading discourages uniformly small costs, and alignment matches encoded and imagined scores. The observed and predicted penalties constrain feasible step bounds through the dual multiplier $\lambda\ge0$ ($\varepsilon=0.05$); $a,b$ instead weight visual and progress features during planning. We update $\phi$ with AdamW~\cite{adamw2019} on stopped features; the predictive model follows the LeWM objective~\cite{lewm2026}. After training, Eq.~\ref{eq:fit} minimizes calibration squared error over $(a,b,c)$ with the networks fixed; Eq.~\ref{eq:deploy} then optimizes candidate actions with fixed weights. Supplementary Algorithm~\ref{supp-alg:qcg} summarizes this sequence, and Fig.~\ref{fig:calibration} tests the fitted weights.

\begin{table*}[t]\centering
\caption{\textbf{Five-task success (\%).} QCG, LeWM-cont and RC-aux share episode specifications, planner settings and five independent training runs. Other methods follow their cited evaluation configurations. Mean averages tasks within each run, then gives mean $\pm$ population SD. Gain SDs use paired run averages. $\ast$: aggregate SD unavailable; --: incomplete task coverage. Bold marks the best matched-method result.}\label{tab:benchmark}{\fontsize{9}{10.5}\selectfont\setlength{\tabcolsep}{2pt}\input{tables_v87/benchmark}}\end{table*}

\section{Experiments}

\subsection{A systematic evaluation of the cost interface}\label{sec:protocol}
We evaluate TwoRoom, Reacher~\cite{dmc2018}, Push-T, Wall, and Cube from RC-aux~\cite{rcaux2026}. The tasks cover navigation, reaching, contact manipulation, obstacle planning, and block control. We compare QCG, LeWM-cont~\cite{lewm2026}, and RC-aux~\cite{rcaux2026} under identical evaluation settings. Five independent training runs share five fixed groups of 50 episodes per task. Group success is averaged within run; taskwise entries report the mean across five runs and population SD. For the Mean column, we first average the five task rates within each run, then summarize these five averages. Gain SDs use paired run differences. Each method sees the same 250 episode specifications per task, preserving shared test identities and distinguishing trained-model variation from repeated episode evaluation.

TwoRoom, Reacher, and Push-T use 300 candidates and 30 CEM iterations; Cube uses 300/10. Their planning horizon is five and default goal offset is 25. Wall uses 600/20, horizon eight, and receding horizon four. RC-aux weights are 0.35 on the first three tasks, zero on Cube, and 0.85 on Wall. Two development groups are separate from test identities. Goal and search interventions use their predefined fixed groups, the same checkpoints, and the saved fitted weights. \solverrefsbody
 Table~\ref{tab:benchmark} compares DINO-WM~\cite{dinowm2024}, PLDM~\cite{pldm2025}, GCBC~\cite{gcbc2019}, IQL~\cite{iql2021}, IVL~\cite{ogbench2024}, LeWM~\cite{lewm2026}, RC-aux~\cite{rcaux2026}, Sub-JEPA~\cite{subjepa2026}, and TD-JEPA~\cite{tdjepa2026}. The other methods follow their study-specific evaluation configurations: Sub-JEPA averages six runs, whereas TD-JEPA uses ten planning runs on a fixed 50-episode set. The controlled comparison shares episode specifications, planner settings, and five independent training runs across methods.

Supplementary Secs.~\ref{supp-sec:units}--\ref{supp-sec:implementation} and Supplementary Table~\ref{supp-tab:evalsettings} specify evaluation units, planning settings, and implementation details, including the head learning rate and optimizer. Supplementary Sec.~\ref{supp-sec:execution} specifies the image inputs and CEM configuration used to generate the execution examples.

\subsection{Five-task success after continuation}
QCG reaches $93.20\pm0.40\%$ five-task mean success, versus $85.28\pm0.55\%$ for RC-aux~\cite{rcaux2026}, the highest-mean matched baseline, and $78.05\pm0.91\%$ for LeWM-cont~\cite{lewm2026}. The paired gain over RC-aux is $7.92\pm0.46$ points (9.29\% relative), and every task--run comparison is positive. All reported uncertainties here are population SDs across five independently trained models evaluated on fixed episode sets. Averaged over tasks, failure falls from 14.72\% to 6.80\%, a 53.80\% reduction. The paired outcomes explain the direction of this change: 617 QCG-only successes versus 122 RC-aux-only successes yield 495 additional successes in 6,250 run--episode evaluations. Supplementary Secs.~\ref{supp-sec:units} and~\ref{supp-sec:paired} give the uncertainty calculation and taskwise decomposition.

The advantage is largest when action selection must preserve access to a useful continuation. QCG reaches 100\% on TwoRoom and Wall in every training run. Cube, the lowest-scoring task, rises from RC-aux's 76.32\% to 83.52\%; RC-aux deploys visual scoring on this task because its reachability weight is zero; the reduction-matched controls below isolate the contribution of directed information. Reacher rises from 84.32\% to 92.24\%. Push-T remains mixed: QCG's 90.24\% exceeds RC-aux's 87.12\% but is below LeWM-cont's 92.80\%. The contact task favors the continuation baseline, whereas the largest gains over both references occur in obstacle resolution. Table~\ref{tab:benchmark} gives all task rates. Aggregate comparisons alone do not distinguish the contribution of directed information from temporal aggregation, so the next study shares the reduction rule before testing scoring and training choices separately.

\subsection{Geometry under matched reduction}
The fair-gain metric uses a per-run evaluation envelope; the distance-removal metric keeps the checkpoint fixed and removes the directed score. The envelope can differ from subtracting the larger displayed baseline mean because the stronger comparator can change across runs. At offset 25, TwoRoom and Cube retain +4.32 and +5.92 points after matching the reduction. Their same-checkpoint distance effects are +8.32 and +8.16. Reacher and Push-T have fair gains of $-2.24$ and $-1.44$, with distance effects $-0.56$ and $-1.20$. These controls show that a stronger temporal rule accounts for the short-goal Reacher improvement under the original protocol. The geometry contribution is most distinct when the continuation problem extends \mbox{beyond terminal proximity}.

For training run $s$, let $S_{Q,s},S_{L,s},S_{R,s},S_{V,s}$ denote success of QCG-min, LC-min, RC-min, and QCG-L2. Define
\begin{gather}
\Delta_{\rm fair}=\tfrac15\sum_s\bigl[S_{Q,s}-\max(S_{L,s},S_{R,s})\bigr],\label{eq:fair}\\
\Delta_d=\tfrac15\sum_s\bigl[S_{Q,s}-S_{V,s}\bigr].\label{eq:distanceeffect}
\end{gather}

\begin{figure}[t]\centering
\includegraphics[width=\columnwidth]{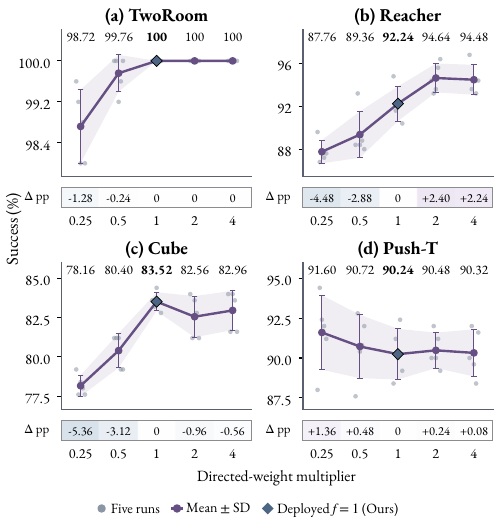}
\caption{\textbf{Across-run calibration response.} Four tasks retain the predefined directed-weight factors. Dots show five runs; curves and bands show means and sample SD, and diamonds mark deployment at factor one. Labels give success; lower strips give mean changes (pp) relative to deployment. Weights are fitted on training clips.}\label{fig:calibration}\end{figure}

Figure~\ref{fig:goal} uses offsets 25, 50, 75, and 100. TwoRoom's retained gains are +4.32, +27.28, +45.60, and +49.44 points. Removing the distance costs +8.32, +36.32, +53.68, and +56.48 points. The five-step planning horizon stays fixed throughout this sweep; the directed score supplies the longer continuation signal. At offset 100, QCG-min reaches 72.88\%, while LC-min and RC-min average 22.88\% and 22.96\%. Under the same reduction, visual scoring and reachability scoring deteriorate substantially earlier than the calibrated directed cost. Cube retains positive fair gains at all four offsets: +5.92, +4.64, +8.08, and +7.36. Its distance effect grows to +14.48 at offset 100. Reacher changes from a negative short-goal fair gain to positive gains at longer offsets under CEM. Push-T has positive long-goal mean gains but reaches only 22.96\% and 18.08\% at offsets 75 and 100, showing that contact-rich control still requires stronger action selection.

Table~\ref{tab:wall} shows that Wall preserves a large effect when every method switches to a hard minimum. The fair gains are +13.04 at the default budget and +12.72 at both tested corners. Same-checkpoint distance removal loses 41.92, 42.32, and 38.08 points. This retained contribution links the distance to obstacle resolution, independently of the original soft-minimum interface.
\begin{table}[t]
\centering
\caption{\textbf{Matched temporal reduction on Wall.} Success (\%), five runs. CEM candidates/iterations are 600/20 (Default), 150/10 (B150), and 600/30 (B600). QCG-L2 uses the same trained model with its directed score disabled during planning.}\label{tab:wall}
\fontsize{7.6}{8.8}\selectfont\setlength{\tabcolsep}{3pt}
\input{tables_v42/wall}
\end{table} The joint pattern suggests a specific role for the directed term. Terminal visual precision is often adequate for short goals; a longer continuation amplifies the difference between visual closeness and actionable progress. A promising intermediate state can guide repeated short-horizon replanning toward the goal, even when terminal image distance supplies a weak ordering. The fixed-offset controls measure this role under shared groups and budgets; the cross-offset sweep describes its behavior as both the goal and available interaction window change. Same-checkpoint comparisons isolate the progress term. On TwoRoom at offset 100, removing $d$ changes QCG-min's 72.88\% to 16.40\%. Identical predictive weights and episode identities locate this gap in candidate scoring.

\begin{figure*}[t]\centering
\captionof{table}{\textbf{QCG ablation.} Success (\%), five runs. The first row is the predictor-only reference. A changes the planning score with QCG parameters fixed; B changes the head or training. $a,b$ weight visual and directed cost, respectively. Ours jointly fits both weights. Mean: five-task average per run, then mean $\pm$ population SD.}\label{tab:ablation}\fontsize{9.1}{10.4}\selectfont\setlength{\tabcolsep}{5pt}\input{tables_v87/ablation}\par\vspace{7pt}
\includegraphics[width=\textwidth]{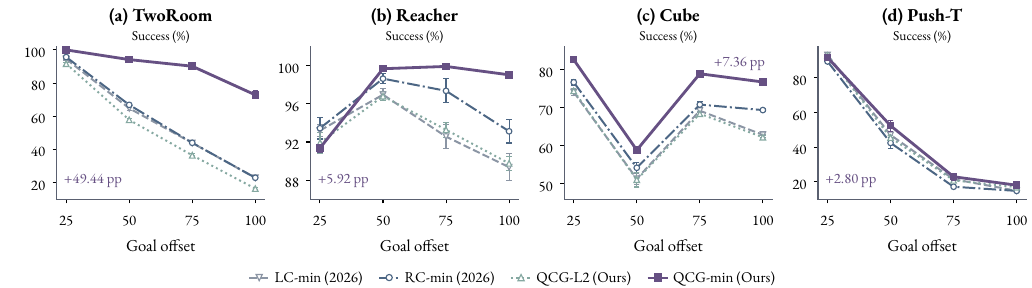}
\captionof{figure}{\textbf{Common reduction exposes the distance contribution.} Task-specific y ranges compare minimum-reduced visual controls, distance removal, and QCG-min. Points and bars show means and SD across five runs; labels give the g100 fair gain. Goal settings have distinct fixed episode groups and interaction budgets twice their offsets; comparisons are made within each setting.}\label{fig:goal}\end{figure*}
\begin{figure*}[t]\centering
\includegraphics[width=\textwidth]{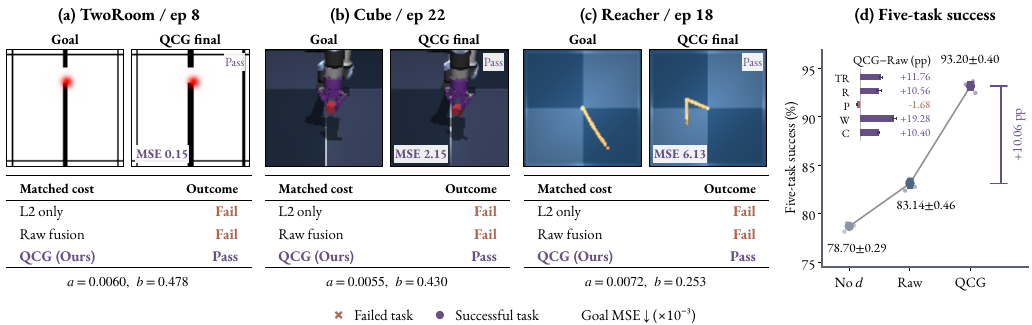}
\caption{\textbf{Scene-linked interventions isolate the score interface.} Panels (a--c) show selected recorded goals and QCG terminal observations. In-image badges give goal-image MSE (units $10^{-3}$; Fig.~\ref{fig:execution}) and completion. Rows give checker outcomes for L2-only, raw-fusion and calibrated scoring with the same model, run, episode and budget; fitted weights appear below. Panel (d) gives five-task mean $\pm$ population SD across five training runs. Calibration adds 10.06 points over raw fusion. Inset: mean paired task gains and population SD; TR/R/P/W/C denote TwoRoom/Reacher/Push-T/Wall/Cube.}\label{fig:spatial}\end{figure*}

\subsection{Ablation study of scoring and head learning}
Table~\ref{tab:ablation} asks three questions: how scoring changes affect a fixed predictor, how head structure and predicted-source supervision matter, and whether the predictive backbone must change. Group A alters deployment scores; Group B changes the head or its training, so their effects are not independent additive contributions. Supplementary Sec.~\ref{supp-sec:coverage} states the coverage and limits of these controls.

Table~\ref{tab:ablation} separates the predictor-only reference, fixed-model scoring changes, and training changes. Visual-only scoring sets $b=0$ while retaining the trained QCG parameters; unit-weight fusion sets $a=b=1$. Fitting $a$ alone holds $b=1$, whereas Ours jointly fits both coefficients. The five-task mean rises from 78.70\% with visual-only scoring to 93.20\% after calibration. On the same checkpoint, calibration supplies 10.06 of the 14.50 points gained over visual scoring and reduces raw fusion's task-averaged failure rate by 59.68\%. Figure~\ref{fig:spatial} links these interventions to recorded goal configurations. The relative contribution of the two features follows task structure. The visual-coefficient-only fit reaches $93.23\pm0.23\%$ overall, slightly above the full fit's $93.20\pm0.40\%$. It attains 94.24\% on Reacher, above the full fit's 92.24\%, while fitting both coefficients improves Cube by 1.60 points. Figure~\ref{fig:calibration} provides the corresponding fixed-weight sensitivity: reducing the directed coefficient to one quarter lowers Cube to 78.16\%, whereas the Reacher curve benefits from larger factors. A common training fit supplies a shared fitting rule across tasks; the sweep shows how the relative feature weights trade terminal precision against directed progress.

Replacing MRN with IQE~\cite{iqe2022} lowers Cube to 80.56\%. Removing predicted-source constraints yields 82.40\%, compared with the full model's 83.52\%. A post-trained head on a frozen backbone retains 99.92\% on TwoRoom, 100\% on Wall, and 82.32\% on Cube. Its five-task mean is $93.10\pm0.45\%$, within 0.10 points of full QCG and 7.82 points above RC-aux. Thus, most of the aggregate gain is retained when only the cost head is learned on fixed predictive features. This result connects the advantage to how the planner scores continuations, complementing the same-checkpoint distance-removal study.

The four-task solver study evaluates the default CEM configuration and candidate-budget corners B150 and B600 with the same checkpoints and coefficients. At g75/B600, the gains are +44.72, +2.96, +7.92, and +3.76 points for TwoRoom, Reacher, Cube, and Push-T. All 24 longer-goal CEM budget conditions retain positive mean fair gains: four tasks, three goal offsets, and two candidate-count corners. Each task's fitted coefficients remain fixed across these goal and budget changes. The retained gains span +0.48 to +52.64 points across this grid. \solverrefsbody iCEM uses sampling memory and correlated exploration, changing which candidate futures the cost must order. Reacher's iCEM fair gains are $-1.36$, $-1.12$, and $-1.04$ at offsets 50, 75, and 100. At g50, removing momentum gives +3.04 points with four of five run differences positive. At g75, removing colored noise gives +0.08 with only two positive runs. A change in candidate generation can therefore alter the utility of the same learned score. Supplementary Sec.~\ref{supp-sec:conditions} gives complete condition matrices and solver responses.

Supplementary Table~\ref{supp-tab:sdiagnostics} gives TwoRoom far-goal Spearman 0.803 for QCG versus 0.300 and 0.291 for the two baselines. Cube's far-goal score is below the continuation baseline, despite positive control gains. \mbox{Planning-cost triangle rates} are lower than both baselines on all five tasks, while clip rankings remain task dependent. These rates concern the combined cost containing squared visual proximity, not the analytical triangle property of the bare head. For $N$ candidate rollouts of depth $H$, Eq.~\ref{eq:deploy} evaluates $NH$ directed source--goal pairs and $N$ terminal visual terms. Temporal reduction requires $O(NH)$ comparisons and introduces no additional predictive rollout. QCG therefore enriches the scoring information while preserving the candidate count and imagined depth; the computation added by the head is measured within the complete planning loop below. QCG has 18.528M parameters versus RC-aux's 18.710M; its 0.493M head is approximately 2.7\% of \mbox{the continuation backbone}. A800 complete-planning-call means at 300 candidates/30 iterations and horizon five are 886.9, 893.1, and 878.6 ms for QCG, LeWM-cont, and RC-aux. The QCG planning-call mean is 8.3 ms above RC-aux (0.94\%) and 6.2 ms below LeWM-cont. The 7.92-point success gain is accompanied by low overhead under this standardized workload and a smaller parameter count. Task-default planner budgets differ from this common timing configuration; the baseline's scoring-only microbenchmark uses \mbox{a different protocol}.  Supplementary Sec.~\ref{supp-sec:cost} details the timing protocol and budgets. QCG reduces parameters by 0.182M (0.97\%) while adding 0.94\% complete-call latency, distinguishing model footprint from runtime. Cost learning complements the architectural and search improvements of JEPA-WM~\cite{jepawm2026} through calibrated candidate ranking at the same fixed imagined depth.

\subsection{Connecting the score to scene-level outcomes}
Goal-image MSE compares normalized executed observations with the target image, rather than measuring prediction error. Environment labels determine completion; matched scoring interventions examine the decision rule. Figure~\ref{fig:execution} shows executed behavior; Fig.~\ref{fig:spatial} tests the score construction through fixed-checkpoint interventions on different recorded episodes. In the selected TwoRoom, Cube, and Reacher cases, L2-only and raw-fusion scoring fail, while calibrated scoring succeeds with the same model, goal, and search budget. These fixed-model interventions connect the scoring changes in Table~\ref{tab:ablation} to observed control outcomes. In Table~\ref{tab:wall}, visual-only success improves by 4.24 points from B150 to B600, reaching 61.92\%. QCG-min retains 100\% across all three budget settings, leaving a 38.08-point gap at B600. This advantage persists as search expands, with the checkpoint and reduction shared. Moving from B150 (150 candidates, ten iterations) to B600 (600 candidates, thirty iterations) repairs $4.24/(100-57.68)=10.02\%$ of the visual-only failures at B150. The tested search increase therefore improves visual-only success without closing the scoring gap. QCG-min reaches 100\% at B150 with $150\times10/(600\times30)=1/12$ of the nominal B600 budget.  

\section{Related work}
World-model control predicts future states to select actions. PlaNet plans through learned latent dynamics~\cite{planet2019}, while Dreamer learns behavior through imagined experience~\cite{dreamer2020,dreamerv3_2025}. TD-MPC attaches terminal values to short model rollouts~\cite{tdmpc2022}; HWM~\cite{hwm2026} and H-JEPA~\cite{hjepa2026} extend temporal abstraction. Terminal values and temporal abstraction connect short rollouts to distant goals. Planning-limit analyses examine the gap between rollout length and goal distance~\cite{planninglimits2026}. QCG supplies a directed continuation cost along the existing rollout and calibrates its weight against terminal visual precision.

Joint-embedding models~\cite{ijepa2023,vjepa2025} learn predictive features without pixel reconstruction. LeJEPA regularizes their distribution with SIGReg~\cite{lejepa2025}, Causal-JEPA studies object-masked interaction learning~\cite{causaljepa2026}, and RoboJEPA studies scaling across embodiments~\cite{robojepa2026}. JEPA-WM examines architecture, objectives and search~\cite{jepawm2026}, while PiJEPA introduces policy-prior planning~\cite{pijepa2026}. QCG acts at the scoring interface between these predictive features and action search. The fixed-backbone control in Table~\ref{tab:ablation} directly examines this distinction between predictive feature learning and cost construction.

Universal value functions~\cite{uvfa2015}, hindsight replay~\cite{her2017}, temporal-difference models~\cite{tdm2018}, contrastive RL~\cite{contrastive2022} and quasimetric representations~\cite{quasirep2025} connect states to goals through learned values or distances. Behavioral invariance~\cite{dbc2021} shapes control-relevant features, while imitation~\cite{gcbc2019} and offline value learning~\cite{iql2021,ogbench2024} learn control from recorded experience. QRL~\cite{qrl2023}, MRN~\cite{mrn2023} and IQE~\cite{iqe2022} supply directed-distance objectives and architectures. Among latent-world-model methods, RC-aux learns budget-conditioned reachability and can use it to discount visual cost~\cite{rcaux2026}. TD-JEPA mines directed temporal costs from trajectory order and selects temporal or visual scoring according to the task~\cite{tdjepa2026}. QCG treats demonstrated durations as feasible upper bounds when learning directed costs. This distinction matters when a demonstrated route exceeds the shortest feasible path. Upper-bound constraints admit shorter continuations, while equality regression targets the demonstrated duration. Calibration then fits the visual and directed weights to training step counts. Positive feature rescaling admits compensating calibration coefficients (Supplementary Sec.~\ref{supp-sec:implementation}). This connects cost learning to deployment: predicted-source supervision trains the score on imagined inputs, and calibration sets its influence relative to visual matching. The fixed-model scoring controls in Table~\ref{tab:ablation} test calibration with unchanged predictive features and directed head.

\section{Conclusion}
QCG combines quasimetric continuation with terminal visual precision through training-only nonnegative calibration. Transition constraints supervise the directed head at observed and imagined states, while calibration fits its contribution relative to the visual term before evaluation. Across five tasks, it reaches $93.20\pm0.40\%$ mean success, improving over RC-aux by 7.92 percentage points (9.29\% relative) in the shared evaluation. Controlled comparisons locate its largest benefits in obstacle planning and long-goal control. Calibration adds 10.06 points over raw fusion, while a frozen predictive backbone retains $93.10\%$ success. Wall reaches 100\% across all three budgets, and the goal and budget sweeps reuse fitted coefficients. QCG thus improves control by learning the value of intermediate progress and calibrating its influence alongside visual goal matching. 
\pagebreak\nobalance
\input{sec/llm_usage_statement_v78}
{\small\bibliographystyle{ieeenat_fullname}\bibliography{QCG_references}}
\clearpage
\appendix
\setcounter{figure}{0}\setcounter{table}{0}\setcounter{equation}{0}\setcounter{algorithm}{0}
\renewcommand{\thefigure}{S\arabic{figure}}
\renewcommand{\thetable}{S\arabic{table}}
\renewcommand{\theequation}{S\arabic{equation}}
\renewcommand{\thealgorithm}{S\arabic{algorithm}}
\renewcommand{\theHfigure}{appendix.\arabic{figure}}
\renewcommand{\theHtable}{appendix.\arabic{table}}
\renewcommand{\theHequation}{appendix.\arabic{equation}}
\renewcommand{\theHalgorithm}{appendix.\arabic{algorithm}}
\section*{Appendix: Supplementary Material}
\setlength{\parfillskip}{0pt plus 1fil}
\input{sec/right_column_table}
\nobalance

\section{Experimental units and reproducibility scope}\label{supp-sec:units}
Five independent training runs share five fixed groups of 50 episodes per task. Group success is averaged within run before computing the mean across five runs and population SD. Repeated evaluation of the same 250 specifications across runs does not create 1,250 independent tasks. Two development groups are held apart from test identities. Each long-goal setting has its own fixed groups and interaction budget; its valid comparison is within that setting.

\paragraph{Cross-task mean and uncertainty.}
Let $S_{m,t,s}$ denote success (\%) for method $m$, task $t$, and run $s$. The Mean column forms $\bar S_{m,s}=\frac15\sum_{t=1}^5S_{m,t,s}$, then reports $\mu_m=\frac15\sum_s\bar S_{m,s}$ and $\sigma_m=[\frac15\sum_s(\bar S_{m,s}-\mu_m)^2]^{1/2}$. Paired gains apply the same summary to $\bar S_{Q,s}-\bar S_{B,s}$, retaining cross-task and cross-method run covariance. Relative gain is $100(\mu_Q-\mu_B)/\mu_B$. RC-aux is the highest-average matched baseline in the main benchmark. Quoted results without paired run vectors retain their aggregate mean with an asterisk for unavailable SD; an incomplete five-task row has no aggregate. The uncalibrated Wall mean is displayed at its recorded two-decimal precision, 80.72\%.

Auxiliary weight sweeps and training-clip diagnostics use between-run SD; timing uses SD across repeated calls. Quantitative analyses use evaluation outcomes and per-run configurations, with the same fixed episode specifications for each matched comparison.

The paired five-task gain over RC-aux is $7.92\pm0.46$ percentage points, reported as mean $\pm$ population SD across five independently trained models. This SD summarizes model-to-model variation on the fixed evaluation sets. Repeated episode specifications do not increase the number of independent trained models; paired outcome counts instead identify which evaluations change outcome.

Cross-task uncertainty depends on how task outcomes vary together within a trained model. With the task index suppressed on the mean, the empirical identity is $\operatorname{Var}_s(\bar S)=\frac1{25}\sum_{t,u}\operatorname{Cov}_s(S_t,S_u)$. The diagonal terms describe taskwise variability; the off-diagonal terms retain joint changes across tasks. Averaging task standard deviations would discard both the square-root transformation and these covariance terms, so it would not recover the uncertainty of the five-task mean. Computing the task average inside each run first preserves this structure directly. The same ordering is used for a paired method difference, before summarizing variation across runs. Consequently, a small SD on the aggregate and a large SD on an individual task can coexist. The paired outcome counts answer a separate question: they identify which shared evaluations change outcome. They do not increase the number of independently trained models used to estimate the aggregate uncertainty.

\begin{figure*}[t]
\centering\includegraphics[width=\textwidth]{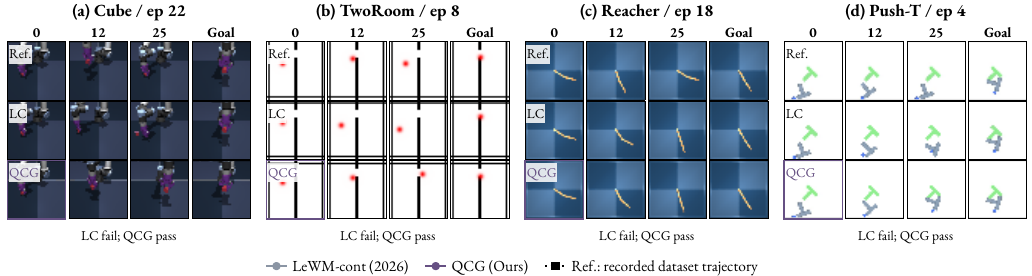}
\caption{\textbf{Reference and execution across four paired cases.} Reference rows use the first recorded 26-frame segment; LC and QCG rows use executed observations at frames 0, 12, and 25. The goal is shown separately. Dataset reference images are recorded trajectories. \parentrefs}\label{supp-fig:sref}
\end{figure*}
\begin{figure*}[t]
\centering\includegraphics[width=\textwidth]{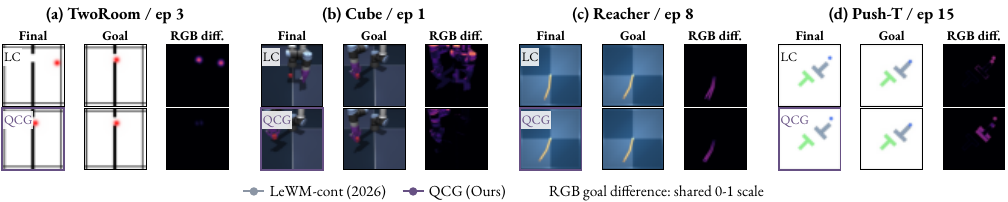}
\caption{\textbf{Terminal configurations and shared goals.} Four paired cases retain final observations, goal images, and absolute RGB difference maps on the same 0--1 scale. Success labels use the environment checker.}\label{supp-fig:sfinal}
\end{figure*}
\begin{figure*}[t]
\centering\includegraphics[width=\textwidth]{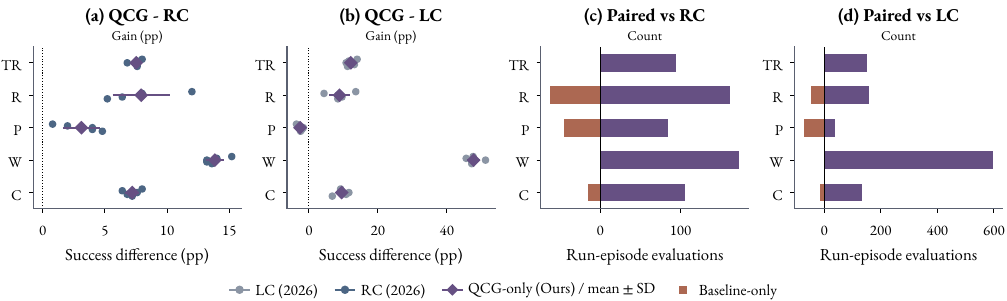}
\caption{\textbf{Run variation and paired outcomes.} Each dot is a training-run difference; diamonds/bars are mean $\pm$ population run SD. Discordance counts sum repeated run--episode evaluations using common episode specifications. \parentrefs}\label{supp-fig:sseed}
\end{figure*}
\begin{figure*}[t]
\centering\includegraphics[width=\textwidth]{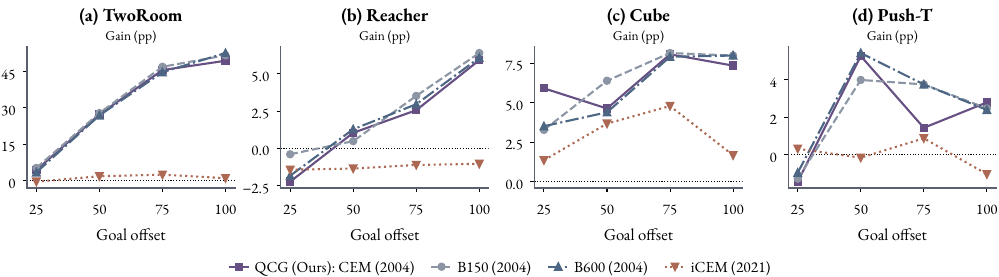}
\caption{\textbf{Goal and solver response.} Four equal task panels retain every predefined goal offset for the default CEM, B150, B600, and iCEM conditions. The fair gain averages the per-run stronger-baseline envelope. \parentrefs{} \solverrefs}\label{supp-fig:ssearch}
\end{figure*}
\begin{figure*}[t]
\centering\includegraphics[width=\textwidth]{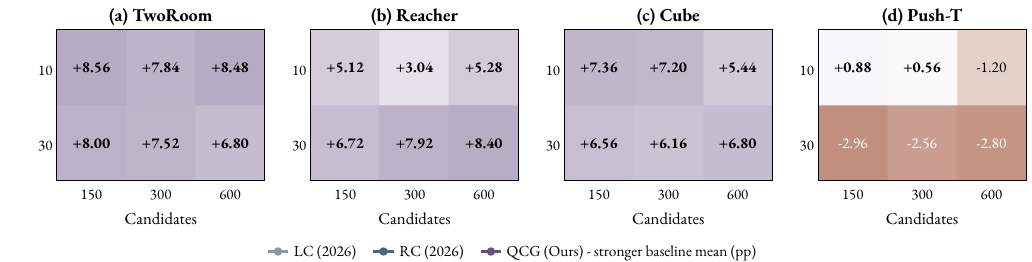}
\caption{\textbf{Original-protocol budget response.} Cells subtract the stronger separately averaged baseline mean, distinct from the fair controls' per-run envelope. Rows index CEM iterations, columns index candidates, and bold indicates positive gains. \parentrefs{}}\label{supp-fig:sbudget}
\end{figure*}

\input{tables_v48/evaluation_settings}

\section{Implementation and analytical details}\label{supp-sec:implementation}

The recorded directed head uses hidden width 512, symmetric/asymmetric dimensions 128/128, AdamW~\cite{adamw2019} at $3\times10^{-4}$, and weight decay $10^{-4}$. Observed transition gaps extend to eight, with tolerance 0.05; predicted-source constraints and alignment both have weight one. Feature inputs are stopped at the backbone. Nonnegative calibration~\cite{lawson1995} uses 2,048 training clips, $K=6$, and a two-step cross-trajectory margin. Cross-trajectory targets are censored proxies, and recorded offsets are feasible trajectory lengths rather than shortest paths. Wall begins with the reproduced 40-epoch initialization and eight continuation epochs, 148 steps per epoch. Its original interface uses a soft-minimum visual cost; the matched control changes every method to a hard minimum. Wall uses the schedule stated above. The continuation baselines are LeWM-cont~\cite{lewm2026} and RC-aux~\cite{rcaux2026}.

\paragraph{Head property.}
For $q(x,g)=\max_j[v_j(x)-v_j(g)]_+$, coordinatewise subadditivity gives $q(x,g)\le q(x,y)+q(y,g)$. Adding the unsquared norm establishes the triangle inequality of the stated MRN-style~\cite{mrn2023} specification. Distinct images can share features, so quasipseudometric is the precise term without injectivity. The fused cost additionally includes squared visual distance and temporal reduction; its control behavior is evaluated separately. The head analysis follows the structured-distance foundations~\cite{quasimetric2022,qrl2023}.

\paragraph{Unit invariance.}
With coefficient vector $w=(a,b,c)^\top$ and design matrix $X$ with columns $\ell,d,1$, positive feature rescaling gives $XD$ with $D=\operatorname{diag}(\alpha,\beta,1)$. The coefficient mapping $w'=D^{-1}w$ preserves feasible nonnegativity and satisfies $XDw'=Xw$. Corresponding minimizers agree on fitted values; nonunique solutions can differ in tie-breaking and predictions outside the calibration sample span. 

For $\alpha>0$, $\min_j(\alpha x_j)=\alpha\min_jx_j$, so inverse coefficient scaling also cancels separately reduced runtime feature scaling. This statement keeps the underlying features and candidate action sequences fixed.

\paragraph{Conditional ranking bound.}
If $|\widehat J(A)-J^*(A)|\le\epsilon_J$ on a fixed candidate set, then inserting approximate scores around the selected minimizer gives $J^*(\widehat A)-J^*(A^*)\le2\epsilon_J$. Also $|\min_jx_j-\min_jy_j|\le\max_j|x_j-y_j|$. The bound is conditional on the candidate-set error.

The calibration residual $e_n=a\ell_n+b d_n+c-r_n$ satisfies $\sum_n e_n=0$. For $a>0$, $\sum_n\ell_ne_n=0$; at $a=0$, the sum is nonnegative, with the analogous condition for $b$. A zero slope describes the feature's incremental utility for fitting the proxy target, rather than its overall value for control.

\par\raggedbottom
\section{Training and planning procedure}
Algorithm~\ref{supp-alg:qcg} summarizes the main-paper training and planning steps. Calibration fits nonnegative slopes $a,b$ and a free intercept $c$ before fixing the parameters. The intercept is common to all candidates, so only $a,b$ enter their ranking. The algorithm follows the main-paper equations, which specify the training losses, the calibration objective and the score used to rank candidate action sequences.
\begin{algorithm}[t]
\caption{QCG training and planning}\label{supp-alg:qcg}
\small
\begin{algorithmic}[1]
\Require Trajectories $\mathcal D$, models $e_\theta,F_\theta,d_\phi$, goal $g$.
\Statex \textbf{Offline learning and calibration}
\State Continue prediction learning; train $d_\phi$ by Eq.~11.
\State Fit $(a,b,c)$ and fix $(a,b)$ on training tuples (Eq.~8).
\While{interaction budget remains}
  \State Encode the observation and goal with $e_\theta$.
  \For{each CEM/iCEM search iteration}
    \State Sample $A$ and predict the latent rollout $\hat z_{1:H}$.
    \State Rank by Eq.~2; update the elite proposal.
  \EndFor
  \State Execute the selected prefix; observe the next image.
\EndWhile
\end{algorithmic}
\end{algorithm}

\section{Evaluation scope}\label{supp-sec:scope}
Paired cases share goals and episode specifications. References use the first 26 recorded frames; execution indices appear in the captions, and completion uses the environment checker. Cross-study configurations follow the main paper; controlled comparisons share evaluation settings. The search-component grid contains 240 additional settings and reuses reference configurations; aggregate analyses include only complete grids.
\section{Visual execution and score construction}\label{supp-sec:execution}
The illustrated execution runs use $224\times224$ image inputs, one-frame history and frame skip one. Their CEM solver uses batch size one, 30 elites and variance scale one.

The paired views in Figs.~\ref{supp-fig:sref} and~\ref{supp-fig:sfinal} show how reference trajectories establish a feasible route, while paired executions show the actions induced by each controller from the same initial condition and goal. TwoRoom exposes access through the doorway; the manipulation cases expose arm and object configurations. Terminal difference maps locate residual appearance error. Small, task-critical object errors can be diluted by background pixels. The reverse Push-T case is retained alongside QCG successes. These selected episodes illustrate behavior; complete evaluation sets determine success rates.

QCG's minimum directed term can credit an intermediate state that enables a continuation even when terminal visual similarity worsens. The visual term preserves goal precision. A detour is preferred when its weighted directed-cost reduction exceeds its terminal visual penalty. The fixed-model interventions in the main paper test this scoring mechanism.

\begin{table}[t]
\caption{Episode identities for paired qualitative cases. LC denotes LeWM-cont (2026); QCG (Ours) uses the full scoring rule.}\label{supp-tab:scases}

\centering\small\setlength{\tabcolsep}{0.7pt}
\small\setlength{\tabcolsep}{2pt}\begin{tabular}{lrrcc}
\toprule Task & Group & Episode & LC (2026) & QCG (Ours) \\
\midrule
TwoRoom & 00 & 1 / 3 / 8 & Fail & Pass \\
Cube & 00 & 1 / 22 / 24 & Fail & Pass \\
Reacher & 00 & 8 / 18 / 39 & Fail & Pass \\
Push-T & 00 & 4 & Fail & Pass \\
Push-T & 00 & 15 & Pass & Fail \\
\bottomrule\end{tabular}
\end{table}

The alignment objective operates before execution, on the directed scores assigned to imagined states. The terminal images instead show observations obtained after actions have been taken and the planner has repeatedly updated its input. These two objects occupy different stages of the control loop. At each update, the encoder receives a new observed image, while action selection again queries predicted features. Applying transition bounds to both source types and aligning their goal scores addresses this repeated change of input distribution. The terminal comparison checks whether the resulting actions reach the desired configuration; it is not an image of an imagined rollout. Training-clip geometry diagnostics characterize the learned scores.
\subsection{Paired outcomes and run variation}\label{supp-sec:paired}

\begin{table}[t]
\centering\small\setlength{\tabcolsep}{0.7pt}
\centering\caption{Paired completion counts across five tasks and five runs. Bold compares QCG-only successes with reverse discordances.}\small\setlength{\tabcolsep}{2pt}\begin{tabular}{lrr}\toprule & \shortstack{RC-aux (2026)\\succeeds} & \shortstack{RC-aux (2026)\\fails} \\\midrule QCG (Ours): pass & 5,208 & \textbf{617} \\ QCG (Ours): fail & 122 & 303 \\\bottomrule\end{tabular}\label{supp-tab:spaired}

\end{table}

The four paired counts in Fig.~\ref{supp-fig:sseed} and Table~\ref{supp-tab:spaired} recover both aggregate success rates: QCG succeeds in $5,208+617=5,825$ evaluations and RC-aux in $5,208+122=5,330$. Their difference is 495 of 6,250 paired run--episode evaluations, or 7.92 percentage points. Among 920 RC-aux failures, QCG resolves 617 (67.07\%); among 5,330 RC-aux successes, 122 (2.29\%) become QCG failures. These fractions have different denominators and retain both directions of change.
Taskwise paired counts are 105 QCG-only versus 15 reverse outcomes on Cube, 161 versus 62 on Reacher, and 84 versus 45 on Push-T. TwoRoom and Wall add 94 and 173 successes with no reverse outcomes. Navigation thus contributes 267 of 495 net additional successes (53.94\%); reaching and manipulation contribute the remaining 228. Each episode specification is counted once per trained model. QCG-only successes exceed reverse outcomes by 5.06:1, and QCG's weakest run has 92.48\% mean success.

\section{Goal distance, reduction, and search}
G denotes goal offset, P the planner, I the removed component, and Cfg. the control setting. The nocol, nomom and nokeep interventions remove colored noise, sampling momentum and elite retention.

In the complete control tables, LC and RC denote LC-min and RC-min. The two QCG variants are labeled V for QCG-L2 (Ours) and Q for QCG-min (Ours).

The goal sweep in Fig.~\ref{supp-fig:ssearch} changes target separation and interaction budget, so comparisons are made within each offset. TwoRoom and Cube retain longer-goal CEM gains, while Reacher is more solver-sensitive.

The two control metrics answer different questions. $\Delta_d$ removes the directed term from the same QCG model; $\Delta_{\rm fair}$ compares QCG-min against the stronger baseline within each run. QCG-L2 scores each rollout by its minimum squared L2 visual distance, without retraining. QCG-min uses the same visual reduction and adds minimum directed cost. These controls separate progress information from temporal aggregation; the default four-task controller instead uses terminal visual distance, and Wall has its separate soft-minimum interface. Negative cells identify settings favoring a comparator. Full values follow in the complete condition tables.
For visual and directed costs $\ell_j,d_j$ and nonnegative weights, $a\min_j\ell_j+b\min_jd_j\le\min_j(a\ell_j+b d_j)$. The two minima may occur at different states, so they do not certify a jointly best intermediate state. Sharing this reduction isolates directed information from temporal aggregation. The default rule instead anchors visual matching at the endpoint while crediting directed progress along the rollout.
\section{Complete condition comparisons}\label{supp-sec:conditions}
\subsection{Temporal reduction, horizons, and short-goal controls}
\begin{table}[t]
\centering\small\setlength{\tabcolsep}{0.7pt}
\caption{Success (\%) and paired gains (pp): Temporal reduction, horizons, and short-goal controls. Five training runs; common evaluation settings within each condition.}
\label{supp-tab:scompletecontrols}\small\setlength{\tabcolsep}{0.7pt}\begin{tabular}{llrrrrrr}
\toprule
Cfg. & Task & \shortstack{LC\\2026} & \shortstack{RC\\2026} & \shortstack{V\\(Ours)} & \shortstack{Q\\(Ours)} & $\Delta_{\rm fair}$ & $\Delta_d$ \\
\midrule
h3 & TwoRoom & 87.76 & 91.68 & 85.28 & \textbf{99.76} & $\mathbf{+8.08}$ & $\mathbf{+14.48}$ \\
h3 & Reacher & 98.32 & 99.12 & 99.04 & \textbf{99.36} & $\mathbf{+0.16}$ & $\mathbf{+0.32}$ \\
h3 & Cube & 70.40 & 73.04 & 69.76 & \textbf{78.16} & $\mathbf{+5.12}$ & $\mathbf{+8.40}$ \\
h3 & Push-T & \textbf{89.68} & 82.00 & 89.60 & 88.88 & $-0.80$ & $-0.72$ \\
h5 & TwoRoom & 94.48 & 95.68 & 91.68 & \textbf{100.00} & $\mathbf{+4.32}$ & $\mathbf{+8.32}$ \\
h5 & Reacher & 93.20 & \textbf{93.44} & 91.92 & 91.36 & $-2.24$ & $-0.56$ \\
h5 & Cube & 74.08 & 76.64 & 74.40 & \textbf{82.56} & $\mathbf{+5.92}$ & $\mathbf{+8.16}$ \\
h5 & Push-T & \textbf{93.12} & 89.44 & 92.88 & 91.68 & $-1.44$ & $-1.20$ \\
h8 & TwoRoom & 96.72 & 97.60 & 95.60 & \textbf{99.68} & $\mathbf{+2.08}$ & $\mathbf{+4.08}$ \\
h8 & Reacher & 91.84 & 92.64 & \textbf{93.28} & 92.40 & $-0.40$ & $-0.88$ \\
h8 & Cube & 73.92 & 76.48 & 74.00 & \textbf{80.64} & $\mathbf{+4.16}$ & $\mathbf{+6.64}$ \\
h8 & Push-T & \textbf{90.72} & 86.88 & 89.52 & 88.64 & $-2.08$ & $-0.88$ \\
g50 & TwoRoom & 64.80 & 66.88 & 57.84 & \textbf{94.16} & $\mathbf{+27.28}$ & $\mathbf{+36.32}$ \\
g50 & Reacher & 96.96 & 98.64 & 96.80 & \textbf{99.68} & $\mathbf{+1.04}$ & $\mathbf{+2.88}$ \\
g50 & Cube & 51.36 & 54.24 & 51.12 & \textbf{58.88} & $\mathbf{+4.64}$ & $\mathbf{+7.76}$ \\
g50 & Push-T & 47.04 & 42.48 & 45.52 & \textbf{52.40} & $\mathbf{+5.28}$ & $\mathbf{+6.88}$ \\
g75 & TwoRoom & 43.92 & 44.00 & 36.48 & \textbf{90.16} & $\mathbf{+45.60}$ & $\mathbf{+53.68}$ \\
g75 & Reacher & 92.56 & 97.36 & 93.28 & \textbf{99.92} & $\mathbf{+2.56}$ & $\mathbf{+6.64}$ \\
g75 & Cube & 69.20 & 70.80 & 68.40 & \textbf{78.88} & $\mathbf{+8.08}$ & $\mathbf{+10.48}$ \\
g75 & Push-T & 21.52 & 17.20 & 20.88 & \textbf{22.96} & $\mathbf{+1.44}$ & $\mathbf{+2.08}$ \\
icem & TwoRoom & 66.08 & \textbf{70.80} & 66.40 & 70.32 & $-0.48$ & $\mathbf{+3.92}$ \\
icem & Reacher & 52.48 & \textbf{53.76} & 53.28 & 52.56 & $-1.44$ & $-0.72$ \\
icem & Cube & 70.56 & 72.08 & 70.24 & \textbf{73.68} & $\mathbf{+1.36}$ & $\mathbf{+3.44}$ \\
icem & Push-T & 60.48 & 55.68 & 59.84 & \textbf{60.80} & $\mathbf{+0.32}$ & $\mathbf{+0.96}$ \\
b150 & TwoRoom & 92.80 & 94.72 & 91.36 & \textbf{99.92} & $\mathbf{+5.20}$ & $\mathbf{+8.56}$ \\
b150 & Reacher & \textbf{93.84} & 93.20 & 93.52 & 93.76 & $-0.40$ & $\mathbf{+0.24}$ \\
b150 & Cube & 72.48 & 75.44 & 72.00 & \textbf{78.72} & $\mathbf{+3.28}$ & $\mathbf{+6.72}$ \\
b150 & Push-T & 90.32 & 86.72 & \textbf{90.64} & 89.04 & $-1.28$ & $-1.60$ \\
b600 & TwoRoom & 95.44 & 96.64 & 92.80 & \textbf{100.00} & $\mathbf{+3.36}$ & $\mathbf{+7.20}$ \\
b600 & Reacher & 95.52 & \textbf{95.92} & 95.76 & 94.64 & $-1.84$ & $-1.12$ \\
b600 & Cube & 76.00 & 78.32 & 74.24 & \textbf{81.84} & $\mathbf{+3.52}$ & $\mathbf{+7.60}$ \\
b600 & Push-T & \textbf{93.28} & 89.76 & 92.48 & 92.32 & $-0.96$ & $-0.16$ \\
\bottomrule\end{tabular}
\end{table}

All entries summarize five training runs. LC-min and RC-min inherit \LC{} and \RC{}. Bold marks row-best success, including ties, or positive gains. Matched scoring in Table~\ref{supp-tab:scompletecontrols} follows the goal-distance setup.

H3/H5/H8 vary predictive depth under the same minimum reduction. TwoRoom reaches 100\% at H5 and 99.68\% at H8, while Cube peaks at H5 among these depths. Longer prediction can expose continuations but also changes prediction error and search. The nonmonotonic response separates the benefit of directed scoring from simply extending the rollout. The episode specifications and interaction window remain fixed within each goal condition.
\subsection{Goal offsets 50 and 75: complete planner comparisons}
\begin{table}[t]
\centering\small\setlength{\tabcolsep}{0.7pt}
\caption{Success (\%) and paired gains (pp): Goal offsets 50 and 75: complete planner comparisons. Five training runs; common evaluation settings within each condition.}
\small\setlength{\tabcolsep}{0.7pt}\begin{tabular}{lllrrrrrr}
\toprule
G & P & Task & \shortstack{LC\\2026} & \shortstack{RC\\2026} & \shortstack{V\\(Ours)} & \shortstack{Q\\(Ours)} & $\Delta_{\rm fair}$ & $\Delta_d$ \\
\midrule
50 & cem & TwoRoom & 64.80 & 66.88 & 57.84 & \textbf{94.16} & $\mathbf{+27.28}$ & $\mathbf{+36.32}$ \\
50 & cem & Reacher & 96.96 & 98.64 & 96.80 & \textbf{99.68} & $\mathbf{+1.04}$ & $\mathbf{+2.88}$ \\
50 & cem & Cube & 51.36 & 54.24 & 51.12 & \textbf{58.88} & $\mathbf{+4.64}$ & $\mathbf{+7.76}$ \\
50 & cem & Push-T & 47.04 & 42.48 & 45.52 & \textbf{52.40} & $\mathbf{+5.28}$ & $\mathbf{+6.88}$ \\
50 & b150 & TwoRoom & 65.04 & 66.24 & 59.12 & \textbf{94.32} & $\mathbf{+27.84}$ & $\mathbf{+35.20}$ \\
50 & b150 & Reacher & 97.04 & 98.88 & 96.88 & \textbf{99.36} & $\mathbf{+0.48}$ & $\mathbf{+2.48}$ \\
50 & b150 & Cube & 49.20 & 50.64 & 50.56 & \textbf{57.04} & $\mathbf{+6.40}$ & $\mathbf{+6.48}$ \\
50 & b150 & Push-T & 44.16 & 40.80 & 43.76 & \textbf{48.16} & $\mathbf{+4.00}$ & $\mathbf{+4.40}$ \\
50 & b600 & TwoRoom & 66.88 & 68.16 & 59.44 & \textbf{95.04} & $\mathbf{+26.88}$ & $\mathbf{+35.60}$ \\
50 & b600 & Reacher & 97.36 & 98.72 & 97.28 & \textbf{100.00} & $\mathbf{+1.28}$ & $\mathbf{+2.72}$ \\
50 & b600 & Cube & 52.72 & 55.44 & 53.44 & \textbf{59.84} & $\mathbf{+4.40}$ & $\mathbf{+6.40}$ \\
50 & b600 & Push-T & 48.72 & 42.80 & 48.96 & \textbf{54.16} & $\mathbf{+5.44}$ & $\mathbf{+5.20}$ \\
50 & icem & TwoRoom & 36.08 & 38.48 & 34.80 & \textbf{40.40} & $\mathbf{+1.76}$ & $\mathbf{+5.60}$ \\
50 & icem & Reacher & \textbf{68.16} & 67.04 & 66.24 & \textbf{68.16} & $-1.36$ & $\mathbf{+1.92}$ \\
50 & icem & Cube & 48.96 & 48.96 & 48.40 & \textbf{53.92} & $\mathbf{+3.68}$ & $\mathbf{+5.52}$ \\
50 & icem & Push-T & 13.60 & 11.84 & 13.52 & \textbf{14.00} & $-0.16$ & $\mathbf{+0.48}$ \\
75 & cem & TwoRoom & 43.92 & 44.00 & 36.48 & \textbf{90.16} & $\mathbf{+45.60}$ & $\mathbf{+53.68}$ \\
75 & cem & Reacher & 92.56 & 97.36 & 93.28 & \textbf{99.92} & $\mathbf{+2.56}$ & $\mathbf{+6.64}$ \\
75 & cem & Cube & 69.20 & 70.80 & 68.40 & \textbf{78.88} & $\mathbf{+8.08}$ & $\mathbf{+10.48}$ \\
75 & cem & Push-T & 21.52 & 17.20 & 20.88 & \textbf{22.96} & $\mathbf{+1.44}$ & $\mathbf{+2.08}$ \\
75 & b150 & TwoRoom & 40.48 & 43.04 & 34.48 & \textbf{90.08} & $\mathbf{+46.96}$ & $\mathbf{+55.60}$ \\
75 & b150 & Reacher & 91.52 & 96.24 & 92.32 & \textbf{99.76} & $\mathbf{+3.52}$ & $\mathbf{+7.44}$ \\
75 & b150 & Cube & 67.52 & 69.04 & 67.04 & \textbf{77.20} & $\mathbf{+8.16}$ & $\mathbf{+10.16}$ \\
75 & b150 & Push-T & 17.04 & 16.56 & 17.44 & \textbf{21.20} & $\mathbf{+3.76}$ & $\mathbf{+3.76}$ \\
75 & b600 & TwoRoom & 45.04 & 45.28 & 37.28 & \textbf{90.96} & $\mathbf{+44.72}$ & $\mathbf{+53.68}$ \\
75 & b600 & Reacher & 93.04 & 97.04 & 94.08 & \textbf{100.00} & $\mathbf{+2.96}$ & $\mathbf{+5.92}$ \\
75 & b600 & Cube & 70.96 & 70.72 & 69.68 & \textbf{79.12} & $\mathbf{+7.92}$ & $\mathbf{+9.44}$ \\
75 & b600 & Push-T & 22.16 & 18.56 & 21.76 & \textbf{25.92} & $\mathbf{+3.76}$ & $\mathbf{+4.16}$ \\
75 & icem & TwoRoom & 20.48 & 25.12 & 20.96 & \textbf{27.84} & $\mathbf{+2.40}$ & $\mathbf{+6.88}$ \\
75 & icem & Reacher & 76.72 & 78.80 & \textbf{80.08} & 78.16 & $-1.12$ & $-1.92$ \\
75 & icem & Cube & 72.16 & 72.96 & 72.00 & \textbf{77.76} & $\mathbf{+4.80}$ & $\mathbf{+5.76}$ \\
75 & icem & Push-T & 5.84 & 4.40 & 5.44 & \textbf{6.88} & $\mathbf{+0.88}$ & $\mathbf{+1.44}$ \\
\bottomrule\end{tabular}\label{supp-tab:sgoals5075}

\end{table}

At offset 50, default CEM gives TwoRoom a +27.28-point fair gain and +36.32-point distance effect. Candidate-budget changes preserve positive fair gains for every task. Under iCEM, Reacher instead has negative fair gain despite a positive distance effect: improving one model's scoring need not exceed an alternative controller.

At offset 75, B600 preserves positive fair gains across all tasks with unchanged fitted coefficients. TwoRoom's +44.72 points accompany 90.96\% success; Push-T's +3.76 points accompany 25.92\%. Reporting absolute success together with relative gains distinguishes persistent improvement from reliable completion of the longer task.
\subsection{Goal offset 100: complete planner comparison}
\begin{table}[t]
\centering\small\setlength{\tabcolsep}{0.7pt}
\caption{Success (\%) and paired gains (pp): Goal offset 100: complete planner comparison. Five training runs; common evaluation settings within each condition.}
\small\setlength{\tabcolsep}{0.7pt}\begin{tabular}{lllrrrrrr}
\toprule
G & P & Task & \shortstack{LC\\2026} & \shortstack{RC\\2026} & \shortstack{V\\(Ours)} & \shortstack{Q\\(Ours)} & $\Delta_{\rm fair}$ & $\Delta_d$ \\
\midrule
100 & cem & TwoRoom & 22.88 & 22.96 & 16.40 & \textbf{72.88} & $\mathbf{+49.44}$ & $\mathbf{+56.48}$ \\
100 & cem & Reacher & 89.36 & 93.12 & 89.76 & \textbf{99.04} & $\mathbf{+5.92}$ & $\mathbf{+9.28}$ \\
100 & cem & Cube & 62.88 & 69.36 & 62.24 & \textbf{76.72} & $\mathbf{+7.36}$ & $\mathbf{+14.48}$ \\
100 & cem & Push-T & 14.88 & 14.80 & 16.96 & \textbf{18.08} & $\mathbf{+2.80}$ & $\mathbf{+1.12}$ \\
100 & b150 & TwoRoom & 19.44 & 22.00 & 14.72 & \textbf{73.68} & $\mathbf{+51.68}$ & $\mathbf{+58.96}$ \\
100 & b150 & Reacher & 86.16 & 92.56 & 86.48 & \textbf{98.96} & $\mathbf{+6.40}$ & $\mathbf{+12.48}$ \\
100 & b150 & Cube & 61.92 & 67.12 & 61.36 & \textbf{75.12} & $\mathbf{+8.00}$ & $\mathbf{+13.76}$ \\
100 & b150 & Push-T & 14.16 & 14.16 & 14.48 & \textbf{17.44} & $\mathbf{+2.48}$ & $\mathbf{+2.96}$ \\
100 & b600 & TwoRoom & 21.60 & 22.40 & 15.84 & \textbf{75.36} & $\mathbf{+52.64}$ & $\mathbf{+59.52}$ \\
100 & b600 & Reacher & 88.16 & 93.04 & 88.72 & \textbf{99.12} & $\mathbf{+6.08}$ & $\mathbf{+10.40}$ \\
100 & b600 & Cube & 63.12 & 68.72 & 62.08 & \textbf{76.72} & $\mathbf{+8.00}$ & $\mathbf{+14.64}$ \\
100 & b600 & Push-T & 15.92 & 15.12 & 17.36 & \textbf{18.48} & $\mathbf{+2.40}$ & $\mathbf{+1.12}$ \\
100 & icem & TwoRoom & 17.52 & 20.32 & 16.40 & \textbf{21.28} & $\mathbf{+0.96}$ & $\mathbf{+4.88}$ \\
100 & icem & Reacher & 84.96 & \textbf{87.84} & 85.12 & 86.96 & $-1.04$ & $\mathbf{+1.84}$ \\
100 & icem & Cube & 71.84 & 74.00 & 72.24 & \textbf{75.68} & $\mathbf{+1.68}$ & $\mathbf{+3.44}$ \\
100 & icem & Push-T & \textbf{5.36} & 5.28 & \textbf{5.36} & 4.72 & $-1.04$ & $-0.64$ \\
\bottomrule\end{tabular}\label{supp-tab:sgoal100}

\end{table}

At offset 100, default CEM gives TwoRoom 72.88\% success versus 16.40\% for its visual-only counterpart, a 56.48-point distance effect at the same five-step predictive horizon. B150 and B600 retain distance effects of 58.96 and 59.52 points, respectively. The directed continuation signal therefore remains useful across these candidate budgets without increasing predictive depth or refitting coefficients.

Cube also retains positive CEM gains. The iCEM Reacher and Push-T rows contain negative fair gains, locating the largest benefit in CEM-based obstacle planning. These results complement the main calibration ablation, whose taskwise changes over raw fusion are +11.76, +10.56, $-1.68$, +19.28 and +10.40 points (10.06-point mean). The Push-T reversal shows that fitting the coefficients can improve the overall mean without benefiting every individual task.
\subsection{Candidate budgets and computational cost}\label{supp-sec:cost}

Search uses CEM~\cite{cem2004} and iCEM~\cite{icem2021}. The original-protocol budget grid in Fig.~\ref{supp-fig:sbudget} subtracts the stronger separately averaged baseline mean, rather than the within-run envelope used by the matched controls. TwoRoom and Cube retain positive entries across the displayed budgets; Reacher and Push-T are more search-sensitive. Keeping these estimators distinct prevents attributing a change in temporal reduction or search effort entirely to the directed head.

\begin{figure}[t]
\centering\includegraphics[width=\columnwidth]{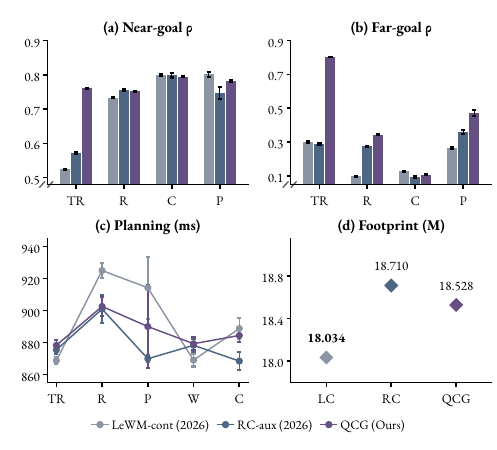}
\caption{\textbf{Ranking, complete-call timing, and footprint.} Near/far Spearman correlations ($\rho$) show training-clip means and SD. A800 timing uses a standardized 300-candidate/30-iteration workload at horizon five, with complete-call SD. Bold labels mark the smallest parameter count. \parentrefs Panels (a,b) start at 0.48 and 0.05, respectively, with marked axis truncation; all error bars are retained.}\label{supp-fig:sdiag}
\end{figure}

Figure~\ref{supp-fig:sdiag} compares ranking and cost. QCG has 18.528M parameters versus RC-aux's 18.710M; its head adds 0.493M to the continuation backbone. The shared A800 workload uses 300 candidates, 30 iterations and horizon five. Complete-call latencies are 886.9 ms for QCG, 893.1 ms for continuation and 878.6 ms for RC-aux, an 8.3 ms (0.94\%) increment over RC-aux. This workload entails 45,000 directed pair evaluations before execution; batching and prediction determine wall-clock cost. The task-default QCG/RC-aux timings are 293.2/290.5 ms for Cube (300 candidates, 10 iterations, horizon five) and 1238.0/1239.9 ms for Wall (600 candidates, 20 iterations, horizon eight).

Training-clip rank correlation measures temporal ordering rather than control success. TwoRoom far-goal Spearman reaches 0.803; Cube remains below continuation on this diagnostic despite improved control. The intervention studies therefore complement the clip-level ranking analysis.
Increasing search effort does not by itself guarantee higher task success. For a fixed score and nested candidate sets $\mathcal A\subseteq\mathcal B$, the optimal score satisfies $\min_{A\in\mathcal B}J(A)\le\min_{A\in\mathcal A}J(A)$. CEM budget changes need not retain the same candidate set, and the score is a learned surrogate for completion. Thus even the nested-set property concerns score optimization.
The directed head accounts for about 2.66\% of QCG parameters, yet the loop evaluates it on each candidate state. Parameter share alone therefore does not predict latency. Complete-call timing includes batching and prediction, and provides the relevant deployment cost alongside success.

\subsection{Search components and structured geometry}\label{supp-sec:searchcomponents}

\begin{figure}[t]
\centering\includegraphics[width=\columnwidth]{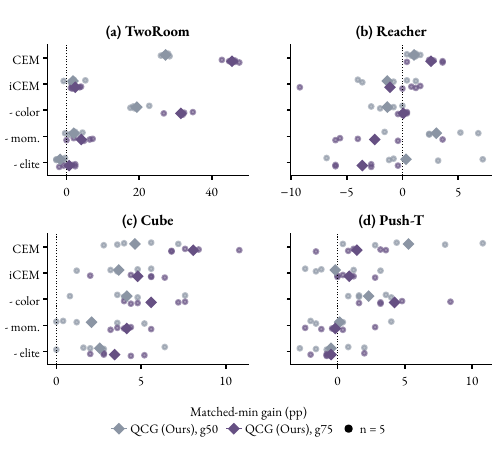}
\caption{\textbf{Search-component interventions across four tasks.} Dots show five paired run differences; diamonds give means at offsets 50 and 75. Removing colored noise, momentum, or elite retention keeps checkpoints and cost coefficients fixed. \parentrefs{} \solverrefs}\label{supp-fig:sinterventions}
\end{figure}
Removing colored noise, momentum or elite retention in Fig.~\ref{supp-fig:sinterventions} changes candidate generation while keeping predictive models and calibrated costs fixed. The full intervention tables retain both positive and negative outcomes. Reacher's offset-50 momentum removal gives a +3.04-point fair gain with four positive run differences, whereas offset-75 noise removal gives +0.08 with two positive runs. The cost's usefulness thus depends on the searched futures.
\subsection{Complete search-component interventions}
\begin{table}[t]
\centering\small\setlength{\tabcolsep}{0.7pt}
\caption{Success (\%) and paired gains (pp): Complete search-component interventions. Five training runs; common evaluation settings within each condition.}
\small\setlength{\tabcolsep}{0.7pt}\begin{tabular}{lllrrrrrr}
\toprule
G & I & Task & \shortstack{LC\\2026} & \shortstack{RC\\2026} & \shortstack{V\\(Ours)} & \shortstack{Q\\(Ours)} & $\Delta_{\rm fair}$ & $\Delta_d$ \\
\midrule
50 & nocol & TwoRoom & 65.36 & 70.00 & 61.60 & \textbf{89.36} & $\mathbf{+19.36}$ & $\mathbf{+27.76}$ \\
50 & nocol & Reacher & 96.56 & \textbf{98.16} & 96.80 & 96.80 & $-1.36$ & $+0.00$ \\
50 & nocol & Cube & 51.92 & 52.96 & 51.36 & \textbf{57.12} & $\mathbf{+4.16}$ & $\mathbf{+5.76}$ \\
50 & nocol & Push-T & 43.04 & 38.80 & 41.20 & \textbf{46.08} & $\mathbf{+2.32}$ & $\mathbf{+4.88}$ \\
50 & nomom & TwoRoom & 35.68 & 37.68 & 34.72 & \textbf{39.84} & $\mathbf{+2.00}$ & $\mathbf{+5.12}$ \\
50 & nomom & Reacher & 64.16 & 66.32 & 64.48 & \textbf{69.36} & $\mathbf{+3.04}$ & $\mathbf{+4.88}$ \\
50 & nomom & Cube & 46.96 & 47.76 & 48.64 & \textbf{50.32} & $\mathbf{+2.08}$ & $\mathbf{+1.68}$ \\
50 & nomom & Push-T & 12.64 & 12.32 & 12.32 & \textbf{13.60} & $\mathbf{+0.16}$ & $\mathbf{+1.28}$ \\
50 & nokeep & TwoRoom & 26.40 & \textbf{27.52} & 25.68 & 26.16 & $-1.76$ & $\mathbf{+0.48}$ \\
50 & nokeep & Reacher & 38.96 & 40.88 & 37.76 & \textbf{41.28} & $\mathbf{+0.32}$ & $\mathbf{+3.52}$ \\
50 & nokeep & Cube & 44.80 & 46.64 & 44.40 & \textbf{49.20} & $\mathbf{+2.56}$ & $\mathbf{+4.80}$ \\
50 & nokeep & Push-T & \textbf{5.44} & 4.96 & 4.80 & 5.12 & $-0.48$ & $\mathbf{+0.32}$ \\
75 & nocol & TwoRoom & 40.72 & 44.16 & 33.68 & \textbf{75.68} & $\mathbf{+31.52}$ & $\mathbf{+42.00}$ \\
75 & nocol & Reacher & 97.12 & 99.12 & 97.60 & \textbf{99.20} & $\mathbf{+0.08}$ & $\mathbf{+1.60}$ \\
75 & nocol & Cube & 73.76 & 74.48 & 74.88 & \textbf{80.32} & $\mathbf{+5.60}$ & $\mathbf{+5.44}$ \\
75 & nocol & Push-T & 17.12 & 14.64 & 17.52 & \textbf{21.44} & $\mathbf{+4.24}$ & $\mathbf{+3.92}$ \\
75 & nomom & TwoRoom & 21.44 & 23.68 & 20.64 & \textbf{28.08} & $\mathbf{+4.08}$ & $\mathbf{+7.44}$ \\
75 & nomom & Reacher & 74.24 & 76.08 & 75.92 & \textbf{76.24} & $-2.48$ & $\mathbf{+0.32}$ \\
75 & nomom & Cube & 71.92 & 71.28 & 71.04 & \textbf{76.40} & $\mathbf{+4.16}$ & $\mathbf{+5.36}$ \\
75 & nomom & Push-T & 5.04 & 5.44 & 5.04 & \textbf{5.76} & $-0.16$ & $\mathbf{+0.72}$ \\
75 & nokeep & TwoRoom & 16.08 & 16.32 & 17.36 & \textbf{17.68} & $\mathbf{+0.72}$ & $\mathbf{+0.32}$ \\
75 & nokeep & Reacher & 45.60 & \textbf{50.08} & 45.20 & 46.96 & $-3.60$ & $\mathbf{+1.76}$ \\
75 & nokeep & Cube & 69.76 & 69.52 & 68.80 & \textbf{73.28} & $\mathbf{+3.44}$ & $\mathbf{+4.48}$ \\
75 & nokeep & Push-T & 2.56 & \textbf{3.28} & 2.64 & 3.04 & $-0.48$ & $\mathbf{+0.40}$ \\
\bottomrule\end{tabular}\label{supp-tab:scomponents}

\end{table}

\begin{table}[t]\RightColumnTable
\centering\small\setlength{\tabcolsep}{0.7pt}
\centering
\caption{\textbf{Training-clip geometry diagnostics.} Five-run means and SD. Near/Far: Spearman correlations; Triangle (\%): planning-cost violations with squared visual distance, separate from the head's analytic property. Bold marks taskwise best means (ties included); arrows show metric direction. Dashes mark missing Wall Far measurements.}\label{supp-tab:sdiagnostics}
\small\setlength{\tabcolsep}{0.7pt}
\input{tables_v48/diagnostics_column}

\end{table}

The interventions remove colored noise (nocol), momentum (nomom) or elite retention (nokeep) one at a time, keeping the trained models and fitted coefficients fixed. At offset 75, TwoRoom retains fair gains of 31.52, 4.08 and 0.72 points, respectively. Reversals on Reacher and Push-T show that directed scoring and candidate generation must be evaluated together as a complete planning interface.

The fair envelope uses the stronger reference within each run. Since $\mathbb E\max(S_{LC},S_{RC})\ge\max(\mathbb E S_{LC},\mathbb E S_{RC})$, it is at least as demanding as subtracting the stronger aggregate mean. For offset-100 TwoRoom under default CEM, the latter gives $72.88-22.96=49.92$ points, versus 49.44 for the fair envelope. This run-adaptive reference is an evaluation statistic, not an additional controller or a deployment selection rule.
The removals are one-at-a-time tests. Their effects cannot be summed to predict simultaneous removals: each changes the candidate distribution, while retained components can alter its consequence. The grid therefore identifies tested scoring-and-search combinations, not independent additive component contributions.
\subsection{Ablation coverage and identifiable effects}\label{supp-sec:coverage}
The fixed-model controls in main Table 3 isolate visual-only scoring, unit-weight fusion and fitted weights; IQE replacement changes head structure, while predicted-source-bound removal changes supervision. The a-only mean of 93.23\% versus 93.20\% for the full fit shows that calibration gains do not establish uniform superiority of fitting both slopes. IQE is higher on Reacher and Push-T, so the architecture comparison is task dependent. 

\subsection{Geometry and ranking diagnostics}

The geometry diagnostics distinguish the directed head from the deployed fused score. The head satisfies its analytic triangle property; squared visual distance need not, as $|0-2|^2=4>1+1$. Temporal reduction further changes the deployed score. QCG's measured planning-cost violation rates are lower than both baselines on all five tasks, but ranking improvements vary by task. On TwoRoom, the rate is 0.061\% versus 0.258\% and 0.402\%, with far-goal Spearman 0.803 versus 0.300 and 0.291. Wall has no far-goal rank entry. These sampled diagnostics complement the task results.
Spearman correlation measures pair ordering and is unchanged by a strictly increasing transformation of a score. It therefore does not identify the relative units needed to add visual and directed costs. Two heads with equal rank correlation can induce different combined rankings when their scales differ and their visual weights are held fixed. Calibration addresses this separate question by fitting the two contributions to the same step-count proxy. Consequently, the correlation, triangle-violation rate and control success answer distinct questions about ordering, score structure and executed behavior. Their joint interpretation is more informative than treating any one diagnostic as a substitute for the others.

\end{document}

%% file: preamble_v88.tex
\usepackage{graphicx,amsmath,amssymb,amsthm,booktabs,multirow,array,xcolor}
\usepackage{microtype,enumitem,longtable,needspace,balance,multicol}
\usepackage[accsupp]{axessibility}

\definecolor{linkblue}{rgb}{0.21,0.49,0.74}
\usepackage[pagebackref,breaklinks,colorlinks,allcolors=linkblue]{hyperref}

\newcommand{\sg}{\operatorname{sg}}

\DeclareMathOperator*{\argmin}{arg\,min}
\newcommand{\LC}{LeWM-cont~\cite{lewm2026}}
\newcommand{\RC}{RC-aux~\cite{rcaux2026}}
\newcommand{\parentrefs}{}
\newcommand{\solverrefs}{}
\setlist[itemize]{leftmargin=*,nosep}
\setlist[enumerate]{leftmargin=*,nosep}

\usepackage{algorithm,algpseudocode}
\algrenewcommand\algorithmicrequire{\textbf{Input:}}
\algrenewcommand\algorithmicensure{\textbf{Output:}}
\algrenewcommand\alglinenumber[1]{\scriptsize #1:}
\newcommand{\parentrefsbody}{LC/RC denote LeWM-cont~\cite{lewm2026}/RC-aux~\cite{rcaux2026}.}
\newcommand{\solverrefsbody}{CEM~\cite{cem2004}; iCEM~\cite{icem2021}.}

%% file: tables_v87/benchmark.tex
\begin{tabular*}{\textwidth}{@{\extracolsep{\fill}}lccccccc@{}}
\toprule
Method & Year & TwoRoom & Reacher & Push-T & Wall & Cube & Mean \\
\midrule
DINO-WM & 2024 & 100.00 & 79.00 & 74.00 & 96.00 & 86.00 & $87.00^{\ast}$ \\
DINO-WM+prop & 2024 & -- & -- & 92.00 & -- & -- & -- \\
PLDM & 2025 & 97.00 & 78.00 & 78.00 & -- & 65.00 & -- \\
GCBC & 2019 & 100.00 & -- & 75.00 & -- & 84.00 & -- \\
IQL & 2021 & 100.00 & -- & 20.00 & -- & 64.00 & -- \\
IVL & 2025 & 100.00 & -- & 33.00 & -- & 56.00 & -- \\
\midrule
LeWM & 2026 & $88.80\!\pm\!3.00$ & $81.20\!\pm\!7.90$ & $90.40\!\pm\!3.00$ & $50.40\!\pm\!6.50$ & $72.40\!\pm\!5.90$ & $76.64^{\ast}$ \\
Sub-JEPA & 2026 & $95.00\pm2.76$ & $84.00\pm4.00$ & $89.00\pm5.33$ & -- & $76.33\pm5.99$ & -- \\
TD-JEPA & 2026 & $100.00\pm0.00$ & $97.00\pm2.40$ & $86.00\pm4.20$ & -- & $82.20\pm2.90$ & -- \\
LeWM-cont & 2026 & $87.84\!\pm\!1.23$ & $83.36\!\pm\!2.08$ & $\mathbf{92.80}\!\pm\!1.31$ & $52.24\!\pm\!1.85$ & $74.00\!\pm\!1.19$ & $78.05\!\pm\!0.91$ \\
RC-aux & 2026 & $92.48\!\pm\!0.39$ & $84.32\!\pm\!1.14$ & $87.12\!\pm\!1.72$ & $86.16\!\pm\!0.74$ & $76.32\!\pm\!0.59$ & $85.28\!\pm\!0.55$ \\
\textbf{QCG (Ours)} & -- & $\mathbf{100.00}\!\pm\!0.00$ & $\mathbf{92.24}\!\pm\!1.44$ & $90.24\!\pm\!1.42$ & $\mathbf{100.00}\!\pm\!0.00$ & $\mathbf{83.52}\!\pm\!0.53$ & $\mathbf{93.20}\!\pm\!0.40$ \\
\midrule
Ours $-$ RC-aux & -- & $+7.52$ & $+7.92$ & $+3.12$ & $+13.84$ & $+7.20$ & $+7.92\!\pm\!0.46$ \\
Ours $-$ LeWM-cont & -- & $+12.16$ & $+8.88$ & $-2.56$ & $+47.76$ & $+9.52$ & $+15.15\!\pm\!1.07$ \\
\bottomrule
\end{tabular*}

%% file: tables_v42/wall.tex
\begin{tabular}{lrrrr}
\toprule
Budget & \shortstack{LC-min\\2026} & \shortstack{RC-min\\2026} & \shortstack{QCG-L2\\(Ours)} & \shortstack{QCG-min\\(Ours)} \\
\midrule
Default & 52.80 & 86.96 & 58.08 & \textbf{100.00} \\
B150 & 50.56 & 87.28 & 57.68 & \textbf{100.00} \\
B600 & 55.28 & 87.28 & 61.92 & \textbf{100.00} \\
\bottomrule
\end{tabular}

%% file: tables_v87/ablation.tex
\begin{tabular*}{\textwidth}{@{\extracolsep{\fill}}lrrrrrr@{}}
\toprule
Method or controlled change & TwoRoom & Reacher & Push-T & Wall & Cube & Mean \\
\midrule
LeWM-cont (2026) & 87.84 & 83.36 & 92.80 & 52.24 & 74.00 & $78.05\!\pm\!0.91$ \\
\midrule
\multicolumn{7}{@{}l@{}}{\textit{A. Planning score with QCG parameters fixed}} \\
Visual-only score ($b=0$) & 86.80 & 82.72 & 92.40 & 58.00 & 73.60 & $78.70\!\pm\!0.29$ \\
Unit weights ($a=b=1$) & 88.24 & 81.68 & 91.92 & 80.72 & 73.12 & $83.14\!\pm\!0.46$ \\
Fit $a$ with $b=1$ & 100.00 & 94.24 & 90.00 & 100.00 & 81.92 & $93.23\!\pm\!0.23$ \\
QCG (Ours), fitted $a,b$ & 100.00 & 92.24 & 90.24 & 100.00 & 83.52 & $93.20\!\pm\!0.40$ \\
\midrule
\multicolumn{7}{@{}l@{}}{\textit{B. Head architecture or training changes}} \\
Replace MRN with IQE (2022) & 99.60 & 93.36 & 90.64 & 100.00 & 80.56 & $92.83\!\pm\!0.54$ \\
Remove predicted-source transition bound & 100.00 & 92.08 & 90.80 & 100.00 & 82.40 & $93.06\!\pm\!0.34$ \\
Train head on frozen predictive backbone & 99.92 & 91.52 & 91.76 & 100.00 & 82.32 & $93.10\!\pm\!0.45$ \\
\bottomrule
\end{tabular*}

%% file: sec/llm_usage_statement_v78.tex
\section*{LLM Usage Statement}
\begingroup\looseness=-1
LLMs supported experiment scripting, run coordination, log review, and numerical result aggregation. The authors remain responsible for the methods, experimental conclusions, content accuracy, and final manuscript.\par
\endgroup

%% file: sec/right_column_table.tex
\makeatletter
\let\qcg@rightfloat\relax
\newcommand{\RightColumnTable}{\global\let\qcg@rightfloat\@currbox}
\let\qcg@addtotoporbot\@addtotoporbot
\def\@addtotoporbot{%
  \ifx\@currbox\qcg@rightfloat
    \if@firstcolumn
      \@insertfalse
    \else
      \qcg@addtotoporbot
      \if@insert\global\let\qcg@rightfloat\relax\fi
    \fi
  \else
    \qcg@addtotoporbot
  \fi}
\makeatother

%% file: tables_v48/evaluation_settings.tex
\begin{table}[t]\centering\small
\caption{Four-task default evaluation settings. $H$: horizon; $R$: executed prefix; $N$: candidates; $I$: CEM iterations; $G$: goal offset; $B$: interaction budget.}\label{supp-tab:evalsettings}
\setlength{\tabcolsep}{2.3pt}\begin{tabular}{lrrrrrr}
\toprule Task & $H$ & $R$ & $N$ & $I$ & $G$ & $B$ \\
\midrule
TwoRoom & 5 & 5 & 300 & 30 & 25 & 50 \\
Reacher & 5 & 5 & 300 & 30 & 25 & 50 \\
Push-T & 5 & 5 & 300 & 30 & 25 & 50 \\
Cube & 5 & 5 & 300 & 10 & 25 & 50 \\
\bottomrule\end{tabular}
\end{table}

%% file: tables_v48/diagnostics_column.tex
\begin{tabular}{lccc}
\toprule Model & Near $\uparrow$ & Far $\uparrow$ & Triangle $\downarrow$ \\
\midrule
\multicolumn{4}{l}{\textit{TwoRoom}} \\
LC (2026) & $0.524\pm0.000$ & $0.300\pm0.007$ & $0.258\pm0.005$ \\
RC (2026) & $0.573\pm0.003$ & $0.291\pm0.005$ & $0.402\pm0.006$ \\
QCG (Ours) & $\mathbf{0.760\pm0.002}$ & $\mathbf{0.803\pm0.002}$ & $\mathbf{0.061\pm0.008}$ \\
\multicolumn{4}{l}{\textit{Reacher}} \\
LC (2026) & $0.733\pm0.002$ & $0.097\pm0.003$ & $6.702\pm0.030$ \\
RC (2026) & $\mathbf{0.756\pm0.002}$ & $0.276\pm0.002$ & $11.968\pm0.171$ \\
QCG (Ours) & $0.751\pm0.001$ & $\mathbf{0.345\pm0.003}$ & $\mathbf{5.054\pm0.051}$ \\
\multicolumn{4}{l}{\textit{Push-T}} \\
LC (2026) & $\mathbf{0.801\pm0.007}$ & $0.264\pm0.007$ & $7.120\pm0.054$ \\
RC (2026) & $0.748\pm0.018$ & $0.360\pm0.011$ & $12.591\pm0.234$ \\
QCG (Ours) & $0.782\pm0.003$ & $\mathbf{0.471\pm0.019}$ & $\mathbf{4.229\pm0.138}$ \\
\multicolumn{4}{l}{\textit{Wall}} \\
LC (2026) & $0.593\pm0.001$ & -- & $9.168\pm0.060$ \\
RC (2026) & $\mathbf{0.771\pm0.002}$ & -- & $36.512\pm0.577$ \\
QCG (Ours) & $0.748\pm0.002$ & -- & $\mathbf{5.230\pm0.130}$ \\
\multicolumn{4}{l}{\textit{Cube}} \\
LC (2026) & $\mathbf{0.799\pm0.003}$ & $\mathbf{0.127\pm0.003}$ & $8.808\pm0.010$ \\
RC (2026) & $0.798\pm0.006$ & $0.095\pm0.006$ & $9.102\pm0.067$ \\
QCG (Ours) & $0.794\pm0.002$ & $0.107\pm0.003$ & $\mathbf{3.786\pm0.166}$ \\
\bottomrule\end{tabular}